\documentclass[11pt]{article}

\usepackage[preprint]{acl}

\usepackage{times}
\usepackage{latexsym}

\usepackage[T1]{fontenc}

\usepackage[utf8]{inputenc}

\usepackage{microtype}

\usepackage{inconsolata}

\usepackage{graphicx}

\usepackage{booktabs}
\usepackage[table]{xcolor}

\usepackage{amsmath,amssymb}

\newcommand{\ms}[2]{\ensuremath{#1_{\scriptscriptstyle\pm #2}}}
\newcommand{\msb}[2]{\ensuremath{\mathbf{#1}_{\scriptscriptstyle\pm #2}}}

\newcommand{\NEGRATIO}{10}
\newcommand{\NEGX}{0.3}
\newcommand{\NEGEPS}{0.005}

\title{A Tiny Head Is All You Need: Quality Estimation Head for Frozen LLMs}

\author{
 \textbf{Tu Anh Dinh}\textsuperscript{1}\thanks{Work done during an internship at Apple.},
 \textbf{Liling Tan}\textsuperscript{2},
 \textbf{Christian Federmann} \textsuperscript{2},
\\
 \textsuperscript{1}Karlsruhe Institute of Technology \\ \texttt{tu.dinh@kit.edu}
\\
 \textsuperscript{2}Apple \\ \texttt{liling\_tan@apple.com,chrf@apple.com}
 }

\begin{document}
\maketitle
\begin{abstract}
Quality Estimation (QE) aims to provide an estimated quality score alongside a model's output.
Prior work has shown that self-evaluating, model-intrinsic QE methods can be more robust in out-of-domain settings than a general external evaluator.
In this work, we propose \textsc{TokenGauge}, a model-intrinsic QE head trained on top of a frozen language model, adding under 0.5\% parameters and 1\% inference time.
\textsc{TokenGauge} assesses each token individually. It takes the model's last hidden state together with the unembedding vector of a candidate token, and predicts whether that token is the correct next output token, yielding a per-token quality score.
The head is trained on the same next-token prediction data that the base model was trained on, which makes its scores reflect the actual knowledge of the underlying language model.
\textsc{TokenGauge} outperforms most supervised QE metrics on out-of-domain biomedical translation, and all of them on translation hallucination detection.
\end{abstract}

\section{Introduction}
Quality Estimation (QE) predicts the quality of a model's output without a ground-truth answer, and has been especially well studied for Machine Translation (MTQE), where evaluation campaigns provide human quality annotations for translation systems' output \cite{kocmi-etal-2024-findings,freitag-etal-2024-llms,zerva-etal-2024-findings}.

Common MTQE approaches are supervised, training a standalone module on (\textit{source}, \textit{translation}, \textit{human score}) triples \cite{cometkiwi,metricx24}. They are fitted to human annotations, so they work well only within the domains and quality ranges those annotations cover \citep{biomqm}.
Self-evaluating approaches instead show that a model's own internal signal gives a more domain-robust quality estimate \cite{fomicheva-etal-2020-unsupervised,zhang-etal-2022-competency}. One of such approaches learn per-token correctness with a trained sigmoid head \citep{SigmoidHead} on top of a frozen language model. The head is a full unembedding layer, which scales with the vocabulary and is memory-heavy to store and run.

To learn per-token correctness without a vocabulary-sized head, we propose \textsc{TokenGauge}. Similar to \citet{SigmoidHead}, we train \textsc{TokenGauge} on top of a frozen language model to learn the per-token correctness. However, \textsc{TokenGauge} is a small two-layer MLP. At each decoding step, it reads the model's last hidden state and the unembedding vector of a candidate token, and predicts whether that token is a correct next token. Therefore, \textsc{TokenGauge}'s trainable size depends only on the language model's hidden size, not the vocabulary size.

Our experiments show that \textsc{TokenGauge} is better calibrated than the model's own softmax probability. It is robust out-of-domain: on biomedical translations scored against human judgments, \textsc{TokenGauge} beats the supervised CometKiwi and MetricX-24-XXL, and nearly matches the much larger XCOMET-XXL-QE.
It also detects hallucinations in translations better than supervised QE, and transfers to non-translation tasks like paraphrasing and question answering.
\textsc{TokenGauge} is very small: it is more than an order of magnitude smaller than the vocabulary-sized head by \citet{SigmoidHead}.
It is also cheap to run, costing under 1\% of generation time, far less than running a separate supervised metric.

\begin{figure*}[t]
\centering
\includegraphics[width=0.89\linewidth]{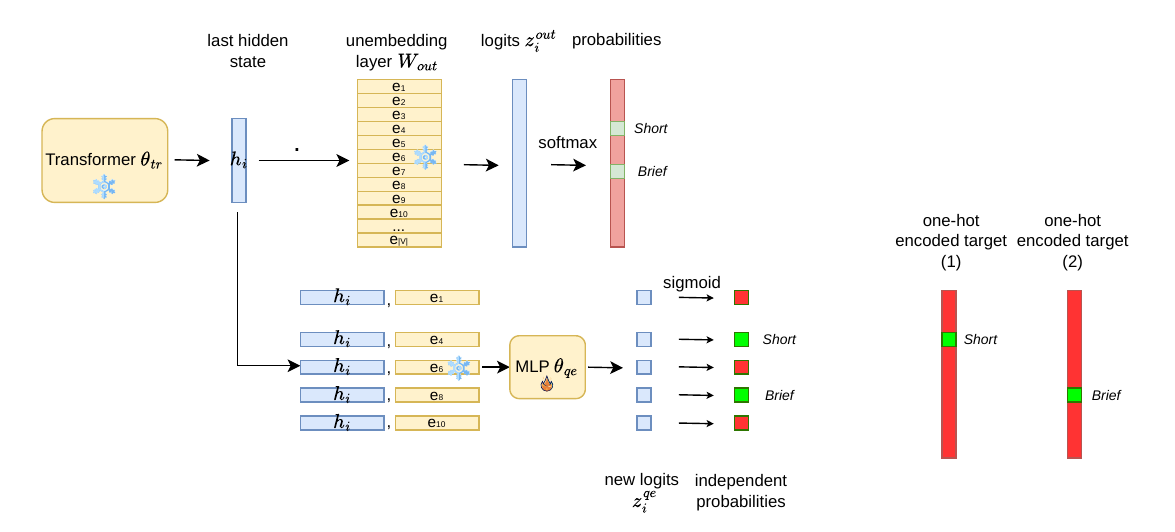}
\caption{\textsc{TokenGauge} on top of a frozen language model. At step $i$, the head takes the last hidden state $\mathbf{h}_i$ and the unembedding vector $\mathbf{e}_v$ of a candidate token, and predicts whether the token is the correct next output. 
In the example, \emph{Short} and \emph{Brief} are valid next tokens: softmax (top) must split probability mass between them, so each receives a low score, whereas sigmoid (bottom) scores tokens independently and can give both a high score.}
\label{fig:tokengauge}
\end{figure*}

\section{The \textsc{TokenGauge} Head}
\label{sec:method}

\paragraph{Motivation}
Natural language is ambiguous \citep{10.1093/oso/9780199292332.003.0009,bond-etal-2019-testing}, and at each decoding step several different tokens can be equally correct \citep{fan-etal-2018-hierarchical,pmlr-v80-ott18a,DBLP:conf/iclr/HoltzmanBDFC20}.
The softmax normalization forces the token probabilities to sum to one, so the probability mass is split among these valid options and a correct token can receive a low probability that underestimates the true quality \citep{wang-etal-2020-inference,BoostedProb,SigmoidHead}.
The training process further amplifies this effect, where the model is optimized against a single reference token per step and is pushed to concentrate probability on one option even when several are correct, leaving its probabilities poorly calibrated as a quality signal \citep{meister-etal-2020-generalized}.

\paragraph{Head Architecture} \textsc{TokenGauge} scores a candidate token with a \emph{sigmoid} $\sigma$ rather than a softmax.
A sigmoid scores every token independently, so several correct tokens can receive high scores at once.
\textsc{TokenGauge} is a small two-layer MLP that reads the frozen model's last hidden state $\mathbf{h}_i$ at decoding step $i$ and the unembedding vector $\mathbf{e}_v$ of a candidate token $v$, and outputs a single logit for whether $v$ is a correct next token (Figure~\ref{fig:tokengauge}):
\begin{align*}
\mathbf{f}_{i,v} &= \bigl[\, \mathbf{h}_i \,;\; \mathbf{h}_i \odot \mathbf{e}_v \,;\; |\mathbf{h}_i - \mathbf{e}_v| \,\bigr] \in \mathbb{R}^{3d} \\
\mathrm{score}_{i,v} &= \sigma(\textsc{TokenGauge}(\mathbf{f}_{i,v}))
\end{align*}
where $\odot$ is the element-wise product, and $d$ is the hidden size of the model.
Neither $\mathbf{h}_i$ nor $\mathbf{e}_v$ grows with the vocabulary, so the head's parameter count depends only on $d$: \textsc{TokenGauge} stays tiny even for large vocabularies, whereas a full unembedding head as in \citet{SigmoidHead} grows with $|\mathcal{V}|$ (Table~\ref{tab:headsize}).
Appendix~\ref{sec:head-ablations} ablates the hidden-state layer and the head's input features, depth, and capacity, and shows that the input features and layer matter more than the architecture or capacity. We take $\mathbf{h}_i$ from the last layer and use the $\mathbf{f}_{i,v}$ above as our default configuration.

\begin{table}[htbp]
\centering
\scriptsize
\setlength{\tabcolsep}{3pt}
\begin{tabular}{lrrrr}
\toprule
Base & $|\mathcal{V}|$ & $d$ & Sigmoid & \textsc{TokenGauge} \\
\midrule
Tower-7B & 32{,}000 & 4{,}096 & 131M & 12.6M \\
OLMo-2-1B & 100{,}352 & 2{,}048 & 206M & 6.3M \\
OLMo-Hybrid-7B & 100{,}352 & 3{,}840 & 385M & 11.8M \\
\bottomrule
\end{tabular}
\caption{Trainable head parameters. Sigmoid Head \citep{SigmoidHead} is a full unembedding layer ($|\mathcal{V}| \times d$), whereas \textsc{TokenGauge} is a two-layer MLP with hidden width 1024 and input dimension $3d$.}
\label{tab:headsize}
\end{table}

\paragraph{Training} The base model stays frozen. We train only the \textsc{TokenGauge} head by \emph{negative sampling} on the base model's own next-token data, so training requires no human-labeled quality scores.
At each decoding step, the reference token is a positive example and a few other tokens are drawn as negatives, excluding the ones the base model itself scores highly, since those are likely valid alternatives that should not be penalized (Appendix~\ref{sec:neg-sampling}). We train the head with binary cross-entropy loss and list the hyperparameters in Appendix~\ref{sec:hyperparams}.

\begin{table*}[t]
\centering
\small
\begin{tabular}{@{}lcccc@{}}
\toprule
 & \multicolumn{2}{c}{WMT24} & \multicolumn{2}{c}{BioMQM\textsuperscript{OOD}} \\
\cmidrule(lr){2-3}\cmidrule(lr){4-5}
Method & self-gen & force-decode & self-gen & force-decode \\
\midrule
\multicolumn{5}{@{}l}{\textit{Model-intrinsic (\textbf{\textdagger} marks \textsc{TokenGauge} when it is best or tie-best)}} \\
\textsc{TokenGauge} & \ms{0.602}{0.023}\textsuperscript{\textbf{\textdagger}} & \ms{0.176}{0.012}\textsuperscript{\textbf{\textdagger}} & \ms{0.471}{0.044}\textsuperscript{\textbf{\textdagger}} & \ms{0.317}{0.017}\textsuperscript{\textbf{\textdagger}} \\
Sigmoid & \ms{0.563}{0.025} & \ms{0.190}{0.011} & \ms{0.413}{0.050} & \ms{0.294}{0.019} \\
Boosted & \ms{0.586}{0.019} & \ms{0.153}{0.011} & \ms{0.483}{0.038} & \ms{0.290}{0.014} \\
Softmax & \ms{0.228}{0.017} & \ms{0.066}{0.012} & \ms{0.134}{0.020} & \ms{0.099}{0.005} \\
\midrule
\multicolumn{5}{@{}l}{\textit{External}} \\
CometKiwi & \ms{0.564}{0.027} & \msb{0.348}{0.017} & \ms{0.659}{0.047} & \ms{0.182}{0.021} \\
XCOMET-XXL-QE & \msb{0.748}{0.024} & \ms{0.339}{0.017} & \msb{0.725}{0.014} & \msb{0.327}{0.009} \\
LaBSE & \ms{0.029}{0.036} & \ms{0.175}{0.022} & \ms{0.197}{0.027} & \ms{-0.016}{0.006} \\
BLASER-2.0-QE & \ms{0.388}{0.015} & \ms{0.209}{0.008} & \ms{0.509}{0.018} & \ms{0.147}{0.007} \\
MetricX-24-XXL & \ms{0.704}{0.011} & \ms{0.346}{0.009} & \ms{0.639}{0.016} & \ms{0.265}{0.009} \\
\bottomrule
\end{tabular}
\caption{Pearson correlation of \textsc{TokenGauge} against the baselines on \textbf{Tower-7B}.}
\label{tab:general}
\end{table*}

\paragraph{Inference}
The output text is generated by the frozen base model as usual.
\textsc{TokenGauge} runs alongside generation, reusing the hidden state at each decoding step to score the produced token, and we aggregate the per-token scores into a sentence-level quality score by taking their product (Appendix~\ref{sec:aggregation}).
\textsc{TokenGauge} adds only its own small parameter count on top of the frozen base and negligible wall-clock overhead (Appendix~\ref{sec:efficiency}).

\section{Experimental Setup}
\label{sec:setup}

We train and test \textsc{TokenGauge} as follows.

\paragraph{Base models:} TowerInstruct-7B \citep{tower_llm_2024}, OLMo-2-1B \citep{olmo20242olmo2furious}, OLMo-Hybrid-7B \citep{olmo7b}. Each head is trained on the base model's own next-token data from its final training stage,
so training gives it no data advantage over the model's own softmax. Appendix~\ref{sec:substitute-data} shows a head trained on a generic substitute corpus still works, even for an encoder-decoder base, NLLB-1.3B \citep{nllb}.

\textbf{Test sets:} Machine Translation on WMT24 \citep{kocmi-etal-2024-findings} (in-domain) and BioMQM \citep{biomqm} (out-of-domain, biomedical); hallucination detection on HAT \citep{hat}. We also test on non-translation tasks: paraphrasing and question answering (Appendix~\ref{sec:nonmt}). Details of the datasets used are in Appendix~\ref{sec:data_stat}.

\textbf{Modes:} \emph{self-generated}, where \textsc{TokenGauge} scores the model's own output; and \emph{force-decoded}, where \textsc{TokenGauge} scores an existing output with a gold quality label.

\textbf{Gold quality:} human annotations for force-decoded translations and for HAT; reference-based XCOMET-XL \citep{xcomet} pseudo-gold \citep{dinh-etal-2024-quality} for self-generated translations.

\textbf{Metrics:} Pearson, Spearman, and z-normalized Krippendorff $\alpha$ \citep{krippendorff2004content} for MT; F1 and Matthews correlation coefficient for HAT.

\textbf{Baselines:} model-intrinsic methods, needing no human-labelled quality data: Softmax, BoostedProb (Boosted), Sigmoid Head (Sigmoid) \citep{BoostedProb,SigmoidHead}; supervised external: CometKiwi \citep{cometkiwi}, XCOMET-XXL-QE \citep{xcomet}, BLASER-2.0-QE \citep{barrault2023seamlessm4t}, MetricX-24-XXL \citep{juraska-etal-2024-metricx}; unsupervised external: LaBSE \citep{labse}.

Reported numbers are bootstrap mean$_{\pm\mathrm{std}}$ over 1000 resamples (seed 42); for settings averaged over several language pairs, we resample each pair independently.
In all result tables, bold marks the single best method in each comparison; \textbf{\textdagger} marks \textsc{TokenGauge} whenever it is the best model-intrinsic method or ties with it within the sum of their bootstrap standard deviations.

\section{Results and Discussion}
\subsection{General Results}

Table~\ref{tab:general} compares \textsc{TokenGauge} against the baselines on Pearson correlation. Results on Spearman and Krippendorff $\alpha$ are in Appendix~\ref{sec:general-full}.

\paragraph{\textsc{TokenGauge} beats or ties the other model-intrinsic methods.}
Across all settings, \textsc{TokenGauge} has the best or tied-best Pearson among the model-intrinsic methods (Softmax, BoostedProb, Sigmoid Head).

\paragraph{Out-of-domain advantage}
On BioMQM force-decoded against human scores, \textsc{TokenGauge} (Pearson 0.317) beats the supervised CometKiwi, BLASER-2.0-QE, and MetricX-24-XXL (0.182, 0.147, 0.265) and nearly matches XCOMET-XXL-QE (0.327), despite using no human QE data and a much smaller head.
In-domain on WMT24, supervised methods generally do better, since WMT24 matches their training domain.
On self-generated BioMQM, \textsc{TokenGauge} also falls behind supervised methods (0.471 vs.\ CometKiwi's 0.659). However, self-generated outputs are scored against XCOMET-XL pseudo-gold, which is in the same COMET family as CometKiwi and XCOMET-XXL-QE and could wrongly favor them.

\paragraph{Reading the model matters, not just avoiding human labels.}
LaBSE also uses no human quality data, but it scores translations by source--translation embedding similarity alone, without reading the generating model.
It performs worse than \textsc{TokenGauge} (BioMQM force-decode Pearson $-0.016$ vs.\ 0.317), showing that \textsc{TokenGauge}'s advantage comes from reading the model's own signal.

\paragraph{The advantage holds on other base models.}
\textsc{TokenGauge} keeps its advantages on OLMo-2-1B and OLMo-Hybrid-7B (Appendix~\ref{sec:general-full}).

\subsection{Sentence-Level Hallucination Detection}

\begin{table}[h]
\centering
\small
\setlength{\tabcolsep}{2pt}
\begin{tabular}{lll}
\toprule
Method & F1 $\uparrow$ & MCC $\uparrow$ \\
\midrule
\multicolumn{3}{l}{\textit{Model-intrinsic (\textbf{\textdagger} marks \textsc{TokenGauge} best/tie-best)}} \\
\textsc{TokenGauge} & \ms{0.328}{0.008}\textsuperscript{\textbf{\textdagger}} & \ms{0.290}{0.008}\textsuperscript{\textbf{\textdagger}} \\
Sigmoid & \ms{0.317}{0.007} & \ms{0.281}{0.008} \\
Boosted & \ms{0.333}{0.007} & \ms{0.305}{0.007} \\
Softmax & \ms{0.277}{0.006} & \ms{0.259}{0.006} \\
\midrule
\multicolumn{3}{l}{\textit{External, supervised}} \\
CometKiwi & \ms{0.206}{0.005} & \ms{0.184}{0.006} \\
XCOMET-XXL-QE & \ms{0.180}{0.006} & \ms{0.129}{0.006} \\
MetricX-24-XXL & \ms{0.222}{0.006} & \ms{0.186}{0.006} \\
BLASER-2.0-QE & \ms{0.193}{0.006} & \ms{0.143}{0.007} \\
\midrule
\multicolumn{3}{l}{\textit{External, unsupervised}} \\
LaBSE & \ms{0.137}{0.004} & \ms{0.084}{0.005} \\
\bottomrule
\end{tabular}
\caption{Sentence-level hallucination detection on HAT.}
\label{tab:hat}
\end{table}

We test \textsc{TokenGauge} on hallucination detection for translation on the HAT benchmark, which labels each translation by whether it contains a hallucination (Table~\ref{tab:hat}).
We use the QE scores as hallucination score, and tune the decision threshold on HAT's validation split.

\textbf{The model-intrinsic methods detect hallucinations better than the supervised and unsupervised external metrics.}
\textsc{TokenGauge} reaches 0.328 F1 and 0.290 MCC, tied with BoostedProb (0.333, 0.305) and well above the supervised methods, e.g.\ XCOMET-XXL-QE (0.180 F1, 0.129 MCC). The unsupervised LaBSE is weaker still (0.137 F1), as on Machine Translation.

\section{Related Work}
\label{sec:related}
Machine Translation QE metrics are typically external to the translation system, either trained on human quality annotations \citep{cometkiwi,xcomet,metricx24,tan-monz-2025-remedy} or obtained by prompting a large language model to judge the translation \citep{kocmi-federmann-2023-large,fernandes-etal-2023-devil,feng-etal-2025-mad,proietti-etal-2026-pear}.

Self-evaluating approaches instead score a translation from signals produced during decoding.
\citet{fomicheva-etal-2020-unsupervised} use the softmax distribution and Monte Carlo dropout uncertainty of an NMT model as unsupervised quality indicators; \citet{zhang-etal-2022-competency} add a self-estimator that reconstructs the source sentence from the decoder's representations; \citet{sarti-etal-2025-unsupervised} score individual words instead of whole sentences from the model's own uncertainty; and \citet{NEURIPS2025_e46f7f5c} fine-tune the translation model so its calibrated likelihood itself becomes a quality signal.
Beyond Machine Translation, self-evaluating QE is more commonly framed as \emph{Uncertainty Quantification} \citep{fadeeva-etal-2023-lm}, spanning information-based methods that read output probabilities \citep{fomicheva-etal-2020-unsupervised}, ensemble-based methods that sample multiple outputs \citep{kuhn2023semantic,dinh-niehues-2023-perturbation}, self-validation methods that prompt the model to judge itself \citep{kadavath2022language}, density-based out-of-distribution methods \citep{ren2023outofdistribution}, and, more recently, lightweight probes over a frozen model's own computations \citep{zhang-etal-2025-icr,khanmohammadi-etal-2025-calibrating,srey-etal-2025-unsupervised,SigmoidHead,tan-etal-2026-basecal}.

\textsc{TokenGauge} is our information-based lightweight probe: it reads a signal the model already produces during decoding and learns to turn it into a better-calibrated quality score.

\section{Conclusion}
We presented \textsc{TokenGauge}, a lightweight, token-level Quality Estimation head that is built on top of a frozen language model.
It scores each candidate token directly from the model's own hidden state and embedding, and multiplies the per-token scores into a single sentence-level quality estimate.
Training relies only on the model's own next-token prediction data, so no human quality labels are needed.
Because it shares the same forward pass as generation, the added inference cost of obtaining a score is negligible.
Across our experiments, \textsc{TokenGauge} gives a generally more reliable quality signal than the model's own softmax probability.
The gain is largest out-of-domain, where it surpasses the supervised CometKiwi and MetricX-24-XXL on biomedical translations judged by humans.
It further generalizes beyond correlation-based scoring, detecting hallucinations better than both CometKiwi, MetricX-24-XXL and the much larger XCOMET-XXL-QE.

\section*{Limitations}
Firstly, \textsc{TokenGauge} requires white-box access to the base model.
The head uses the model's hidden state and its token unembedding vectors, so it cannot be applied to models available only through an output-text API.
Secondly, part of our evaluation relies on automatic gold signals rather than human judgments.
Self-generated translations are scored against XCOMET-XL pseudo-gold, and the self-generated non-translation outputs use a Gemini~2.5~Pro judge for the binary labels.
We therefore treat the force-decoded settings, where human annotations are available, as the decisive comparison.
Thirdly, we aggregate the per-token scores into a sentence-level score by taking their product. A product decays with length, which may introduce a length bias, though we find the product to be the best aggregation on the out-of-domain setting (Appendix~\ref{sec:aggregation}).
Lastly, we train each head configuration once, so the ablation differences we report reflect a single training run and do not account for run-to-run variance from random initialization.

\bibliography{custom}

\appendix

\section{Head Architecture and Hidden-State Depth}
\label{sec:head-ablations}

We consider two head inputs: input~A, the plain concatenation $[\mathbf{h}_i; \mathbf{e}_v]$, and input~B, the feature $\mathbf{f}_{i,v} = [\mathbf{h}_i; \mathbf{h}_i\odot\mathbf{e}_v; |\mathbf{h}_i-\mathbf{e}_v|]$ of Section~\ref{sec:method}, our default.

\subsection{Different Hidden State Depth}
Table~\ref{tab:depth} sweeps the hidden-state layer used by \textsc{TokenGauge} on Tower-7B (layers $-1$ to $-15$), using a two-layer MLP with input~B and hidden width 1024, in the WMT24 force-decode setting (the four language pairs with human annotations) scored against human gold.

\textbf{The last layer gives the best QE.}
The last layer ($-1$) is best on all three metrics. Pearson and $\alpha$ collapse for earlier layers ($\alpha$ falls from 0.153 to 0.001), while Spearman declines only mildly (0.244 to 0.185), so what degrades is the scale of the scores rather than their ranking.
We therefore use the last layer for \textsc{TokenGauge}.

\begin{table}[h]
\centering
\small
\setlength{\tabcolsep}{3pt}
\begin{tabular}{lccc}
\toprule
Layer & Pearson & Spearman & $\alpha$ \\
\midrule
\multicolumn{4}{l}{\textit{Tower-7B}} \\
$-1$  & \msb{0.176}{0.006} & \msb{0.244}{0.006} & \msb{0.153}{0.007} \\
$-3$  & \ms{0.142}{0.006} & \ms{0.226}{0.006} & \ms{0.132}{0.007} \\
$-5$  & \ms{0.108}{0.006} & \ms{0.215}{0.006} & \ms{0.108}{0.006} \\
$-7$  & \ms{0.080}{0.006} & \ms{0.203}{0.006} & \ms{0.084}{0.006} \\
$-9$  & \ms{0.067}{0.007} & \ms{0.197}{0.006} & \ms{0.029}{0.011} \\
$-11$ & \ms{0.056}{0.007} & \ms{0.191}{0.006} & \ms{0.030}{0.010} \\
$-13$ & \ms{0.045}{0.008} & \ms{0.189}{0.006} & \ms{0.027}{0.010} \\
$-15$ & \ms{0.013}{0.009} & \ms{0.185}{0.006} & \ms{0.001}{0.011} \\
\bottomrule
\end{tabular}
\caption{QE performance of \textsc{TokenGauge} using the hidden state from different layers, on Tower-7B, in correlation to human gold quality (WMT24 force-decode). The head is a two-layer MLP with input~B and hidden width 1024.}
\label{tab:depth}
\end{table}

\subsection{Different Head Architecture}
Table~\ref{tab:arch} compares head designs at a matched parameter budget ($\sim$33.6M) on Tower-7B, in the WMT24 force-decode setting scored against human gold.
All heads take the same inputs as \textsc{TokenGauge}, the hidden state $\mathbf{h}$ and a candidate token's unembedding vector $\mathbf{e}$, and emit a single per-token logit, trained with the same negative sampling and binary cross-entropy objective; they differ only in how they combine $\mathbf{h}$ and $\mathbf{e}$.
Besides the two-layer \textbf{MLP} of \textsc{TokenGauge} (Section~\ref{sec:method}), for which we also try input~A in place of the default input~B, we consider four alternatives.
\textbf{GLU} gates the hidden state in embedding space and dots it with the token vector, $(\,(W_v\mathbf{h}) \odot \sigma(W_g\mathbf{h})\,)^{\top}\mathbf{e}$; its size is fixed at $2d^2$, so we use it as the parameter-matching anchor for the other heads.
\textbf{Bilinear} projects both sides into a shared space and dots them, $(W_a\mathbf{h})^{\top}(W_b\mathbf{e})$.
\textbf{GELU-Bilinear} is the same, but replaces each linear projection with a two-layer MLP with a GELU non-linearity, testing whether a non-linear projection helps.
These heads are \emph{pointwise}: each token is scored from its own hidden state alone.
\textbf{Seq-Attn} is instead context-aware: a causal self-attention layer first mixes in the hidden states of previous tokens, and the resulting representation is scored against $\mathbf{e}$ with a bilinear readout.
It is the only head that can capture cross-token signal, such as repetition or fluency, at the cost of roughly twice the parameters, so it is not capacity-matched.

\textbf{The input features matter.}
The pointwise heads (MLP input B, GLU, Bilinear, GELU-Bilinear) cluster tightly, and cross-token causal attention (Seq-Attn) is consistently worse despite roughly twice the parameters.
The input, by contrast, makes a large difference: at the matched budget, the MLP with input~B far outperforms the plain-concatenation input~A (0.176 vs.\ 0.053 Pearson).
We therefore adopt a two-layer MLP with input~B for \textsc{TokenGauge}.

\begin{table}[htbp]
\centering
\small
\setlength{\tabcolsep}{3pt}
\begin{tabular}{lccc}
\toprule
Head & Pearson & Spearman & $\alpha$ \\
\midrule
\multicolumn{4}{l}{\textit{Tower-7B}} \\
MLP (input A) & \ms{0.053}{0.007} & \ms{0.203}{0.006} & \ms{0.023}{0.010} \\
MLP (input B) & \msb{0.176}{0.006} & \msb{0.245}{0.006} & \msb{0.152}{0.006} \\
GLU & \ms{0.167}{0.006} & \ms{0.237}{0.006} & \ms{0.151}{0.007} \\
Bilinear & \ms{0.160}{0.006} & \ms{0.230}{0.006} & \ms{0.143}{0.007} \\
GELU-Bilinear & \ms{0.153}{0.006} & \ms{0.230}{0.006} & \ms{0.137}{0.006} \\
Seq-Attn & \ms{0.093}{0.006} & \ms{0.206}{0.006} & \ms{0.097}{0.006} \\
\bottomrule
\end{tabular}
\caption{QE performance of different \textsc{TokenGauge} head architectures at a matched parameter budget ($\sim$33.6M) on Tower-7B, WMT24 force-decode, in correlation to human gold quality.}
\label{tab:arch}
\end{table}

\paragraph{Head capacity.}
Table~\ref{tab:paramsweep} scales the head's capacity two ways on Tower-7B: by \emph{width} (the hidden dimension, at fixed depth~2) and by \emph{depth} (the number of layers, at fixed width~1024), in the same WMT24 force-decode setting as Tables~\ref{tab:depth} and~\ref{tab:arch}.

\textbf{QE quality is capacity-saturated.}
Neither axis helps: growing the width leaves all three metrics flat, and adding layers behaves the same way, with two layers already at or near the best.
Scaling the plain-concatenation input~A stays low ($\alpha$ around 0.02) at every width, so more capacity does not fix a weak input.
This indicates that the bottleneck is the training signal, not the head size.

\begin{table}[h]
\centering
\small
\setlength{\tabcolsep}{1pt}
\textit{(a) Width sweep} --- depth 2, hidden dim scaled to $1\times$/$2\times$/$4\times$ budget \\[3pt]
\begin{tabular}{lccc}
\toprule
Head & $1\times$ & $2\times$ & $4\times$ \\
\midrule
\multicolumn{4}{l}{\textit{Tower-7B $\cdot$ Pearson}} \\
MLP (input A) & \ms{0.053}{0.007} & \msb{0.059}{0.007} & \msb{0.059}{0.007} \\
MLP (input B) & \ms{0.176}{0.006} & \msb{0.177}{0.006} & \ms{0.175}{0.006} \\
Bilinear & \msb{0.160}{0.006} & \ms{0.156}{0.006} & \ms{0.158}{0.006} \\
GELU-Bilinear & \ms{0.153}{0.006} & \ms{0.156}{0.006} & \msb{0.159}{0.006} \\
\multicolumn{4}{l}{\textit{Tower-7B $\cdot$ Spearman}} \\
MLP (input A) & \ms{0.203}{0.006} & \msb{0.204}{0.006} & \msb{0.204}{0.006} \\
MLP (input B) & \msb{0.245}{0.006} & \ms{0.244}{0.006} & \ms{0.242}{0.006} \\
Bilinear & \msb{0.230}{0.006} & \msb{0.230}{0.005} & \ms{0.227}{0.006} \\
GELU-Bilinear & \msb{0.230}{0.006} & \ms{0.228}{0.006} & \ms{0.226}{0.006} \\
\multicolumn{4}{l}{\textit{Tower-7B $\cdot$ $\alpha$}} \\
MLP (input A) & \ms{0.023}{0.010} & \msb{0.027}{0.010} & \ms{0.026}{0.010} \\
MLP (input B) & \msb{0.152}{0.006} & \msb{0.152}{0.007} & \ms{0.151}{0.006} \\
Bilinear & \msb{0.143}{0.007} & \msb{0.143}{0.007} & \ms{0.141}{0.006} \\
GELU-Bilinear & \ms{0.137}{0.006} & \msb{0.142}{0.006} & \ms{0.138}{0.006} \\
\bottomrule
\end{tabular}

\vspace{8pt}
\textit{(b) Depth sweep} --- MLP input B, fixed width 1024, $L$ layers \\[3pt]
\begin{tabular}{lcccc}
\toprule
 & $L{=}1$ & $L{=}2$ & $L{=}3$ & $L{=}4$ \\
\midrule
\multicolumn{5}{l}{\textit{Tower-7B}} \\
Pearson  & \ms{0.167}{0.006} & \msb{0.176}{0.006} & \ms{0.175}{0.006} & \ms{0.174}{0.006} \\
Spearman & \msb{0.249}{0.006} & \ms{0.244}{0.006} & \ms{0.238}{0.006} & \ms{0.238}{0.006} \\
$\alpha$ & \ms{0.148}{0.007} & \msb{0.153}{0.007} & \ms{0.148}{0.007} & \ms{0.149}{0.007} \\
\bottomrule
\end{tabular}
\caption{QE performance as a function of MLP head capacity on Tower-7B, WMT24 force-decode, in correlation to human gold quality. \textit{(a)} scales \textbf{width} (hidden dim) at depth~2, from $1\times$ (33.6M) to $4\times$ (134M); the $1\times$ column is the matched-budget head of Table~\ref{tab:arch}. \textit{(b)} scales \textbf{depth} (number of layers) at fixed width~1024; the $L{=}2$ column is the width-1024 head (layer $-1$ of Table~\ref{tab:depth}).}
\label{tab:paramsweep}
\end{table}

\section{Negative Sampling: Excluding Dominant Tokens}
\label{sec:neg-sampling}
When we sample negative tokens to train the head (Section~\ref{sec:method}), a naive draw from the vocabulary risks picking tokens that are in fact valid alternatives to the reference token; labelling those as negatives would push the head to under-score correct outputs.
To avoid this, at each step we exclude the base model's own \emph{dominant} tokens, the small set of candidates the frozen model already considers plausible.
We identify them with the heuristic of \citet{BoostedProb}, applied to the base model's softmax distribution $p_{(1)} \ge p_{(2)} \ge \dots \ge p_{(|\mathcal{V}|)}$ (sorted in decreasing probability).
Reading down this sorted list, the dominant tokens are the leading block that sits clearly above the long tail of near-zero probabilities; the boundary is the last position $i$ at which the probability \emph{drops sharply} to the next candidate.
A drop $p_{(i)} - p_{(i+1)}$ counts as sharp only if it is large both \emph{relative} to the current probability and in \emph{absolute} terms,
\begin{equation*}
p_{(i)} - p_{(i+1)} \;>\; \max\bigl(x \cdot p_{(i)},\; \epsilon\bigr),
\end{equation*}
with a relative fraction $x$ and a floor $\epsilon$ (Appendix~\ref{sec:hyperparams}); the absolute floor prevents the many tiny drops in the distribution's tail from being mistaken for the boundary.
The cutting point is the \emph{last} such sharp drop, and every token above it forms the dominant set that we remove from the negative pool.
Intuitively, this reuses the base model's own uncertainty as a free signal for which tokens are ambiguous, so the head is never trained to treat a model-plausible token as an error, a form of self-distillation from the frozen model that needs no human labels.

\section{Training Hyperparameters}
\label{sec:hyperparams}
We train each \textsc{TokenGauge} head with the AdamW optimizer at learning rate $1\mathrm{e}{-4}$ with a cosine schedule (no warmup) and weight decay $0.01$, at an effective batch size of 72, for up to 10 epochs with early stopping (patience of 3 evaluations, evaluated every 600 steps, keeping the best checkpoint by validation loss); in practice the heads converge by about epoch 3.
Only the head is updated; the base model is frozen.
The head is a two-layer MLP with hidden width 1024 and input dimension $3d$, using the last-layer hidden state ($\text{hidden\_state\_index}=-1$).
For negative sampling, we draw \NEGRATIO{} negatives per positive token, sampled in proportion to token frequency in the training data, and then exclude the base model's ``dominant'' next-token candidates, identified by the drop-based heuristic in Appendix~\ref{sec:neg-sampling} with relative fraction $x = \NEGX$ and absolute floor $\epsilon = \NEGEPS$.
We use the same recipe for all four base models; only the per-device batch/gradient-accumulation split and the training corpus differ.
Each head is trained on the base model's own instruction-tuning data, except for the encoder--decoder NLLB-1.3B, which uses TowerBlocks as a substitute corpus (Appendix~\ref{sec:substitute-data}). In each case we hold out a small validation split for early stopping.
Training a Tower-7B head takes about 7.3 hours on 8 H100 GPUs; the OLMo-2-1B head takes about 2.4 days on 4 A100 GPUs.

\section{Token-to-Sentence Aggregation}
\label{sec:aggregation}

\begin{figure}[ht]
\centering
\includegraphics[width=\linewidth]{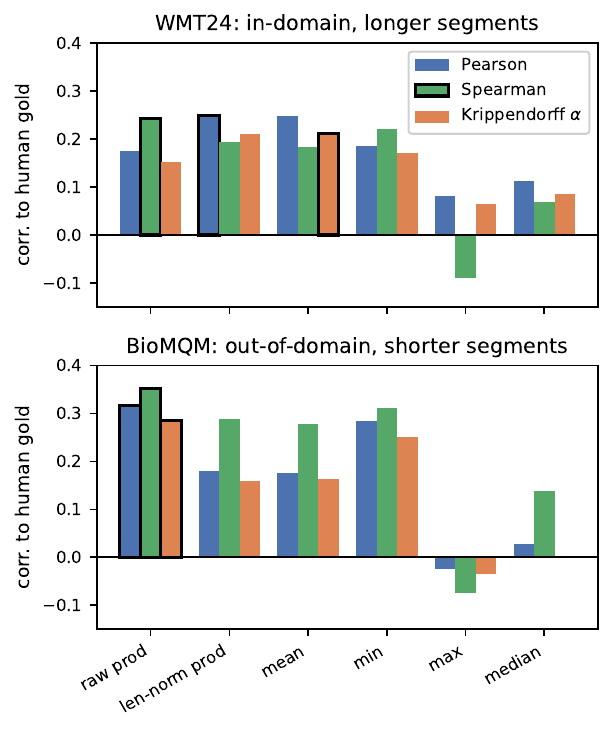}
\caption{Effect of the token-to-sentence aggregation on \textsc{TokenGauge}, on the two force-decode settings (vs.\ human gold); the best aggregation per metric is outlined.}
\label{fig:aggregation}
\end{figure}

\textsc{TokenGauge} combines the per-token scores into a sentence-level score by taking their product (Section~\ref{sec:method}).
We ablate this choice against five alternatives, on the two force-decode settings scored against human gold: the length-normalized product (equivalently, the geometric mean, i.e.\ the mean of the per-token log-scores), the arithmetic mean, and the per-token minimum, maximum, and median (Figure~\ref{fig:aggregation}).

\textbf{The best aggregation is setting-dependent.}
On WMT24, whose segments are long but the domain is relatively easy, the raw product carries a mild length bias (longer outputs get lower scores), and length-normalizing it, or using the mean, recovers a little calibration (Pearson $0.176 \rightarrow 0.250$).
On BioMQM, whose segments are shorter and harder, the raw product is decisively best (Pearson $0.317$ vs.\ $0.176$ for the mean): here length normalization mostly rewards short segments and hurts.
Taking the \texttt{max} or \texttt{median} per-token score is weak in both settings, while the \texttt{min} (the worst token) is competitive with the product; the same pattern holds for the other model-intrinsic methods.
On ranking (Spearman), the raw product is the best aggregation in both settings.
We keep the raw product throughout the paper: it is the strongest aggregation on the out-of-domain setting we care most about, the best ranker everywhere, competitive in-domain, and the most natural choice, reading the sentence score as the joint probability that every token is correct.

\section{Inference Efficiency}
\label{sec:efficiency}
Beyond its small parameter count (Table~\ref{tab:headsize}), \textsc{TokenGauge} piggybacks on the generation forward pass, so a quality score is nearly free.
We measure the \emph{marginal} cost of obtaining a quality score alongside the translation, $\text{time}(\text{generate}{+}\text{QE}) - \text{time}(\text{generate})$, end-to-end on one H100 (80\,GB, bf16) (Table~\ref{tab:efficiency}).

\textbf{A quality score is essentially free with \textsc{TokenGauge}.}
On top of the frozen base it adds only 12.6M parameters on Tower-7B and 6.3M on OLMo-2-1B (0.2\% and 0.4\% of the base model, against the vocabulary-sized Sigmoid Head's 131M and 206M), under 1\% of generation wall-clock (about 1--2\,ms per sentence, within measurement noise), the same regime as the free Softmax/BoostedProb signals.

\textbf{Supervised methods are far costlier}, running as a separate model over the (source, translation) pair: CometKiwi (0.6B) adds about 30\,ms per sentence (+15\%), and XCOMET-XXL-QE (10.7B) adds about 350\,ms, nearly tripling Tower's inference time.

\begin{table}[h]
\centering
\small
\setlength{\tabcolsep}{4pt}
\begin{tabular}{@{}lrr@{}}
\toprule
 & \multicolumn{2}{c}{QE params; added time} \\
\cmidrule(lr){2-3}
Method & Tower-7B & OLMo-2-1B \\
\midrule
\textit{base model (generation)} & \textit{7B; 191.7 ms} & \textit{1B; 121.2 ms} \\
\midrule
\multicolumn{3}{@{}l}{\textit{Model-intrinsic (added to the frozen base, one pass)}} \\
Softmax / Boosted & 0; +0.1\% & 0; +0.7\% \\
\textsc{TokenGauge} & 12.6M; +0.9\% & 6.3M; $\approx$0\% \\
Sigmoid & 131M; +0.7\% & 206M; $\approx$0\% \\
\midrule
\multicolumn{3}{@{}l}{\textit{External (a separate model, second pass)}} \\
CometKiwi & 0.6B; +15.4\% & 0.6B; +24.4\% \\
XCOMET-XXL-QE & 10.7B; +184\% & 10.7B; +291\% \\
\bottomrule
\end{tabular}
\caption{Cost of QE score per translation: the size of the QE component and the added wall-clock as a percentage of plain-generation time. \emph{Model-intrinsic} methods run in the same forward pass as generation. The \emph{external} supervised metrics are instead standalone models run in a second pass.}
\label{tab:efficiency}
\end{table}

\section{Data Statistics}
\label{sec:data_stat}

\paragraph{Training Data} For Tower and NLLB, we use TowerBlocks \citep{tower_llm_2024} with 638k samples. For OLMo-2-1B, we use Tulu-3 SFT mixture \citep{lambert2024tulu3} with 939k samples. For OLMo-Hybrid-7B, we use Dolci SFT mixture \citep{olmo7b} with 2.15M samples.

\paragraph{Test Data} As described in Section~\ref{sec:setup}, for Machine Translation, we use WMT24 \citep{kocmi-etal-2024-findings} and BioMQM \citep{biomqm}, a biomedical set that is out-of-domain for many supervised QE approaches. For Tower we evaluate the nine English-to-X language pairs it supports, and for the English-centric OLMo models we evaluate English-German and English-Spanish.
For hallucination detection, we use the HAT benchmark \citep{hat} on the 18 language pairs Tower-7B supports. For paraphrasing, we use PAWS-X \citep{paws}; for question answering, we use GSM8k \citep{gsm8k} (math) and TruthfulQA \citep{truthfulqa} (general).

Test-set sizes per language pair are roughly 850--880 segments for WMT24 self-generated and 6.8--7.1k for WMT24 force-decoded, and 275--515 for BioMQM self-generated and 1.6--6.1k force-decoded (the force-decoded sets are larger as they include outputs from multiple MT systems); the non-translation sets have 2{,}000 (PAWS-X), 1{,}319 (GSM8k), and 817 (TruthfulQA) examples.

\section{Full Machine Translation Results}
\label{sec:general-full}

\paragraph{Performance on Different Metrics} Table~\ref{tab:general-full} reports the full set of correlation metrics (Pearson, Spearman, and Krippendorff $\alpha$) that Table~\ref{tab:general} summarizes with Pearson only. Across all settings, \textsc{TokenGauge} has the best or tied-best Pearson and Krippendorff $\alpha$ among the model-intrinsic methods. On Spearman, it sometimes trails Softmax and BoostedProb: the Softmax probability assumes a single correct next token, so it ranks well but is poorly scaled, while \textsc{TokenGauge} learns that several tokens can be correct, trading a little ranking for better calibration.

\begin{table*}[ht]
\centering
\small
\setlength{\tabcolsep}{4pt}
\textit{(a) self-generated (vs.\ XCOMET-XL pseudo-gold)} \\[3pt]
\begin{tabular}{@{}lllllll@{}}
\toprule
 & \multicolumn{2}{c}{Pearson} & \multicolumn{2}{c}{Spearman} & \multicolumn{2}{c}{Krippendorff $\alpha$} \\
\cmidrule(lr){2-3}\cmidrule(lr){4-5}\cmidrule(lr){6-7}
Method & WMT24 & BioMQM\textsuperscript{OOD} & WMT24 & BioMQM\textsuperscript{OOD} & WMT24 & BioMQM\textsuperscript{OOD} \\
\midrule
\multicolumn{7}{@{}l}{\textit{Model-intrinsic (\textbf{\textdagger} marks \textsc{TokenGauge} when it is best or tie-best)}} \\
\addlinespace[2pt]
\textsc{TokenGauge} & \ms{0.602}{0.023} \textsuperscript{\textbf{\textdagger}} & \ms{0.471}{0.044}\textsuperscript{\textbf{\textdagger}} & \ms{0.635}{0.022} & \ms{0.499}{0.040}\textsuperscript{\textbf{\textdagger}} & \ms{0.543}{0.025}\textsuperscript{\textbf{\textdagger}} & \ms{0.447}{0.045}\textsuperscript{\textbf{\textdagger}} \\
Sigmoid & \ms{0.563}{0.025} & \ms{0.413}{0.050} & \ms{0.604}{0.023} & \ms{0.470}{0.041} & \ms{0.522}{0.027} & \ms{0.408}{0.049} \\
Boosted & \ms{0.586}{0.019} & \ms{0.483}{0.038} & \ms{0.700}{0.019} & \ms{0.564}{0.037} & \ms{0.537}{0.020} & \ms{0.461}{0.039} \\
Softmax & \ms{0.228}{0.017} & \ms{0.134}{0.020} & \ms{0.714}{0.019} & \ms{0.576}{0.037} & \ms{0.173}{0.015} & \ms{0.115}{0.023} \\
\midrule
\multicolumn{7}{@{}l}{\textit{External}} \\
\addlinespace[2pt]
CometKiwi & \ms{0.564}{0.027} & \ms{0.659}{0.047} & \ms{0.640}{0.021} & \ms{0.737}{0.026} & \ms{0.529}{0.028} & \ms{0.638}{0.046} \\
XCOMET-XXL-QE & \msb{0.748}{0.024} & \msb{0.725}{0.014} & \msb{0.790}{0.016} & \msb{0.750}{0.010} & \msb{0.702}{0.024} & \msb{0.704}{0.013} \\
LaBSE & \ms{0.029}{0.036} & \ms{0.197}{0.027} & \ms{0.029}{0.034} & \ms{0.134}{0.020} & \ms{0.029}{0.037} & \ms{0.174}{0.027} \\
BLASER-2.0-QE & \ms{0.388}{0.015} & \ms{0.509}{0.018} & \ms{0.385}{0.014} & \ms{0.528}{0.016} & \ms{0.360}{0.014} & \ms{0.480}{0.019} \\
MetricX-24-XXL & \ms{0.704}{0.011} & \ms{0.639}{0.016} & \ms{0.749}{0.008} & \ms{0.678}{0.012} & \ms{0.656}{0.011} & \ms{0.611}{0.016} \\
\bottomrule
\end{tabular}

\vspace{8pt}
\textit{(b) force-decoded (vs.\ human gold)} \\[3pt]
\begin{tabular}{@{}lcccccc@{}}
\toprule
 & \multicolumn{2}{c}{Pearson} & \multicolumn{2}{c}{Spearman} & \multicolumn{2}{c}{Krippendorff $\alpha$} \\
\cmidrule(lr){2-3}\cmidrule(lr){4-5}\cmidrule(lr){6-7}
Method & WMT24 & BioMQM\textsuperscript{OOD} & WMT24 & BioMQM\textsuperscript{OOD} & WMT24 & BioMQM\textsuperscript{OOD} \\
\midrule
\multicolumn{7}{@{}l}{\textit{Model-intrinsic (\textbf{\textdagger} marks \textsc{TokenGauge} when it is best or tie-best)}}\\
\addlinespace[2pt]
\textsc{TokenGauge} & \ms{0.176}{0.012}\textsuperscript{\textbf{\textdagger}} & \ms{0.317}{0.017}\textsuperscript{\textbf{\textdagger}} & \ms{0.244}{0.012}\textsuperscript{\textbf{\textdagger}} & \ms{0.353}{0.016} & \ms{0.153}{0.013}\textsuperscript{\textbf{\textdagger}} & \ms{0.287}{0.018}\textsuperscript{\textbf{\textdagger}} \\
Sigmoid & \ms{0.190}{0.011} & \ms{0.294}{0.019} & \ms{0.224}{0.012} & \ms{0.327}{0.017} & \ms{0.163}{0.014} & \ms{0.267}{0.019} \\
Boosted & \ms{0.153}{0.011} & \ms{0.290}{0.014} & \ms{0.262}{0.011} & \ms{0.371}{0.016} & \ms{0.138}{0.012} & \ms{0.260}{0.015} \\
Softmax & \ms{0.066}{0.012} & \ms{0.099}{0.005} & \ms{0.264}{0.011} & \msb{0.407}{0.016} & \ms{0.042}{0.019} & \ms{0.073}{0.007} \\
\midrule
\multicolumn{7}{@{}l}{\textit{External}} \\
\addlinespace[2pt]
CometKiwi & \msb{0.348}{0.017} & \ms{0.182}{0.021} & \ms{0.253}{0.011} & \ms{0.281}{0.017} & \msb{0.310}{0.016} & \ms{0.170}{0.020} \\
XCOMET-XXL-QE & \ms{0.339}{0.017} & \msb{0.327}{0.009} & \msb{0.332}{0.011} & \ms{0.366}{0.007} & \ms{0.308}{0.017} & \msb{0.302}{0.008} \\
LaBSE & \ms{0.175}{0.022} & \ms{-0.016}{0.006} & \ms{0.071}{0.012} & \ms{-0.032}{0.007} & \ms{0.144}{0.022} & \ms{-0.031}{0.007} \\
BLASER-2.0-QE & \ms{0.209}{0.008} & \ms{0.147}{0.007} & \ms{0.139}{0.006} & \ms{0.169}{0.007} & \ms{0.182}{0.008} & \ms{0.126}{0.007} \\
MetricX-24-XXL & \ms{0.346}{0.009} & \ms{0.265}{0.009} & \ms{0.322}{0.005} & \ms{0.347}{0.007} & \ms{0.309}{0.009} & \ms{0.248}{0.008} \\
\bottomrule
\end{tabular}
\caption{QE performance of \textsc{TokenGauge} against the baselines on \textbf{Tower-7B}, across two MT benchmarks and three correlation metrics, split by generation setting: \textit{(a)} self-generated, \textit{(b)} force-decoded. BioMQM\textsuperscript{OOD} denotes out-of-domain, biomedical data. Bold marks the single best result in a column; \textbf{\textdagger} marks \textsc{TokenGauge} whenever it is the best model-intrinsic method or ties best.}
\label{tab:general-full}
\end{table*}

\paragraph{Performance on Other Translation Models} Table \ref{tab:general-olmo} compares \textsc{TokenGauge} to other baselines on models other than Tower-7B: OLMo-2-1B and OLMo-Hybrid-7B, on WMT24, self-generated setting with XCOMET-XL reference-based pseudo-gold. \textsc{TokenGauge} remains best or tie-best amongst the model-intrinsic methods on Pearson and Krippendorff $\alpha$. On OLMo-2-1B it also beats every external baseline except the large XCOMET-XXL-QE (Pearson 0.696 vs.\ CometKiwi's 0.407 and MetricX-24-XXL's 0.690, against 0.815 for XCOMET-XXL-QE); on OLMo-Hybrid-7B it still beats CometKiwi (0.623 vs.\ 0.586) but falls behind both MetricX-24-XXL (0.739) and XCOMET-XXL-QE (0.769).

\begin{table*}[ht]
\centering
\small
\setlength{\tabcolsep}{2.5pt}
\begin{tabular}{@{}lcccccc@{}}
\toprule
 & \multicolumn{2}{c}{Pearson} & \multicolumn{2}{c}{Spearman} & \multicolumn{2}{c}{Krippendorff $\alpha$} \\
\cmidrule(lr){2-3}\cmidrule(lr){4-5}\cmidrule(lr){6-7}
Method & OLMo-2-1B & OLMo-Hybrid-7B & OLMo-2-1B & OLMo-Hybrid-7B & OLMo-2-1B & OLMo-Hybrid-7B \\
\midrule
\multicolumn{7}{@{}l}{\textit{Model-intrinsic (\textbf{\textdagger} marks \textsc{TokenGauge} when it is best or tie-best)}} \\
\addlinespace[2pt]
\textsc{TokenGauge} & \ms{0.696}{0.020}\textsuperscript{\textbf{\textdagger}} & \ms{0.623}{0.018}\textsuperscript{\textbf{\textdagger}} & \ms{0.693}{0.019} & \ms{0.738}{0.017}\textsuperscript{\textbf{\textdagger}} & \ms{0.655}{0.022}\textsuperscript{\textbf{\textdagger}} & \ms{0.559}{0.020}\textsuperscript{\textbf{\textdagger}} \\
Sigmoid & \ms{0.387}{0.027} & \ms{0.430}{0.018} & \ms{0.509}{0.026} & \ms{0.444}{0.019} & \ms{0.355}{0.033} & \ms{0.430}{0.018} \\
Boosted & \ms{0.506}{0.023} & \ms{0.434}{0.020} & \msb{0.825}{0.012} & \ms{0.764}{0.016} & \ms{0.423}{0.022} & \ms{0.363}{0.019} \\
Softmax & \ms{0.292}{0.022} & \ms{0.208}{0.018} & \ms{0.819}{0.012} & \ms{0.762}{0.016} & \ms{0.262}{0.023} & \ms{0.150}{0.014} \\
\midrule
\multicolumn{7}{@{}l}{\textit{External}} \\
\addlinespace[2pt]
CometKiwi & \ms{0.407}{0.033} & \ms{0.586}{0.026} & \ms{0.360}{0.034} & \ms{0.612}{0.025} & \ms{0.401}{0.034} & \ms{0.510}{0.029} \\
XCOMET-XXL-QE & \msb{0.815}{0.016} & \msb{0.769}{0.020} & \ms{0.787}{0.016} & \msb{0.782}{0.018} & \msb{0.766}{0.019} & \msb{0.708}{0.022} \\
LaBSE & \ms{0.402}{0.025} & \ms{0.376}{0.033} & \ms{0.349}{0.031} & \ms{0.291}{0.032} & \ms{0.370}{0.025} & \ms{0.320}{0.035} \\
BLASER-2.0-QE & \ms{0.507}{0.016} & \ms{0.528}{0.018} & \ms{0.485}{0.019} & \ms{0.508}{0.019} & \ms{0.490}{0.016} & \ms{0.481}{0.019} \\
MetricX-24-XXL & \ms{0.690}{0.016} & \ms{0.739}{0.015} & \ms{0.687}{0.015} & \ms{0.779}{0.012} & \ms{0.645}{0.017} & \ms{0.671}{0.016} \\
\bottomrule
\end{tabular}
\caption{QE performance of \textsc{TokenGauge} against the baselines on WMT24, self-generated (vs.\ XCOMET-XL pseudo-gold), for two additional base models (cf.\ Table~\ref{tab:general-full} for Tower-7B). Bold marks the single best result in a column; \textbf{\textdagger} marks \textsc{TokenGauge} whenever it is the best model-intrinsic method or ties best.}
\label{tab:general-olmo}
\end{table*}

\section{Non-Translation Results}
\label{sec:nonmt}

We evaluate \textsc{TokenGauge} on paraphrasing (PAWS-X \citep{paws}) and question answering (GSM8k \citep{gsm8k} and TruthfulQA \citep{truthfulqa}), on the general-purpose OLMo models.
As in Machine Translation, we use \emph{self-generated} and \emph{force-decoded} modes, though force-decoding applies only to PAWS-X; gold quality is a Gemini~2.5~Pro judge for self-generated outputs and the dataset label for force-decoded outputs.
We report two complementary threshold-free metrics, binary cross-entropy (BCE) loss and the PR-AUC of error retrieval, and compare against three baselines used only here: Monte Carlo sequence entropy \citep{malinin2020uncertainty,kuhn2023semantic}, an LLM Self-Judge, and P(True) \citep{kadavath2022language} (Table~\ref{tab:nonmt}).

\textbf{\textsc{TokenGauge} is the best-calibrated single-pass signal, except on math.}
Among the model-intrinsic methods, it has the lowest BCE on the paraphrasing (PAWS-X) and open-ended question-answering (TruthfulQA) settings.
The one exception is the math task GSM8k, where BoostedProb is better calibrated (BoostedProb's 0.820 vs. \textsc{TokenGauge}'s 1.272 on OLMo-2-1B).
Softmax is consistently far worse on BCE.

\textbf{On ranking, the model-intrinsic methods cluster.}
On PR-AUC (ranking metric), no single model-intrinsic method dominates: across the eight settings, \textsc{TokenGauge}, BoostedProb, Softmax, and the Sigmoid Head are each best or tied-best somewhere, with differences often within one standard deviation.
So \textsc{TokenGauge}'s clear BCE advantage is a calibration effect: its product score is well-scaled, while its ranking of good versus bad outputs is mostly on par with the other single-pass signals.

\textbf{The common QE approaches cost more without ranking better.}
Monte Carlo sequence entropy is far behind on BCE in every setting (e.g.\ reaching 11.082 on OLMo-Hybrid-7B PAWS-X self-generated, versus \textsc{TokenGauge}'s 1.373), and so is the LLM Self-Judge except on OLMo-Hybrid-7B GSM8k, where it beats \textsc{TokenGauge} (1.959 vs.\ 2.932); OLMo-Hybrid-7B is plausibly large enough for its self-judgements to carry real signal, which the much smaller OLMo-2-1B lacks on the same task (7.965 vs.\ \textsc{TokenGauge}'s 1.272). On PR-AUC, Monte Carlo entropy never beats the model-intrinsic methods, and the Self-Judge is best only once, on the larger OLMo-Hybrid-7B (PAWS-X self-generated, 0.354 vs.\ \textsc{TokenGauge}'s 0.313), despite both needing extra computation, repeated sampling or a separate judgment pass, rather than coming for free with generation. Monte Carlo entropy also does not apply to the force-decoded settings, where there is no generation to resample.
P(True) has the lowest BCE in several high-error columns, but its ranking is uneven: it is the best ranker only once, again on OLMo-Hybrid-7B (PAWS-X force-decoded, 0.850), and it falls at or below the incorrect-rate baseline on both GSM8k settings and on OLMo-2-1B TruthfulQA (e.g.\ 0.474 vs.\ the 0.519 chance level on OLMo-2-1B GSM8k), matching its known weakness as a self-evaluation baseline \citep{kadavath2022language}.

\textbf{Some self-evaluation settings are hard for every method.}
On TruthfulQA every method is close to chance: the best model-intrinsic PR-AUC of error retrieval barely exceeds the incorrect-rate baseline (by 0.06 on OLMo-2-1B and 0.04 on OLMo-Hybrid-7B), below the margins on most other settings (0.13--0.32).

\begin{table*}[h]
\centering
\scriptsize
\setlength{\tabcolsep}{2.5pt}
\textit{(a) BCE loss} ($\downarrow$) \\[3pt]
\begin{tabular}{@{}lllllllll@{}}
\toprule
 & \multicolumn{4}{c}{OLMo-2-1B} & \multicolumn{4}{c}{OLMo-Hybrid-7B} \\
\cmidrule(lr){2-5}\cmidrule(lr){6-9}
Method & PAWS-X(s) & PAWS-X(f) & GSM(s) & TQA(s) & PAWS-X(s) & PAWS-X(f) & GSM(s) & TQA(s) \\
\midrule
\multicolumn{9}{@{}l}{\textit{Model-intrinsic (\textbf{\textdagger} marks \textsc{TokenGauge} when it is best or tie-best)}} \\
\addlinespace[2pt]
\textsc{TokenGauge} & \msb{0.760}{0.019}\textsuperscript{\textbf{\textdagger}} & \msb{2.692}{0.093}\textsuperscript{\textbf{\textdagger}} & \ms{1.272}{0.060} & \ms{2.447}{0.151}\textsuperscript{\textbf{\textdagger}} & \msb{1.373}{0.033}\textsuperscript{\textbf{\textdagger}} & \ms{2.535}{0.083}\textsuperscript{\textbf{\textdagger}} & \ms{2.932}{0.063} & \ms{5.446}{0.229}\textsuperscript{\textbf{\textdagger}} \\
Sigmoid & \ms{1.363}{0.048} & \ms{5.164}{0.134} & \ms{2.444}{0.083} & \ms{3.255}{0.182} & \ms{4.003}{0.071} & \ms{4.119}{0.103} & \ms{5.786}{0.096} & \ms{5.580}{0.232} \\
Boosted & \ms{1.427}{0.059} & \ms{6.458}{0.159} & \msb{0.820}{0.052} & \ms{4.679}{0.249} & \ms{1.673}{0.065} & \ms{6.598}{0.162} & \msb{0.651}{0.037} & \ms{6.324}{0.259} \\
Softmax & \ms{4.840}{0.147} & \ms{7.280}{0.176} & \ms{7.487}{0.216} & \ms{5.324}{0.257} & \ms{9.614}{0.150} & \ms{7.278}{0.176} & \ms{13.623}{0.152} & \ms{7.668}{0.278} \\
\midrule
\multicolumn{9}{@{}l}{\textit{Common QE}} \\
\addlinespace[2pt]
MC Entropy & \ms{5.425}{0.165} & -- & \ms{7.700}{0.225} & \ms{5.418}{0.276} & \ms{11.082}{0.157} & -- & \ms{13.909}{0.145} & \ms{7.915}{0.283} \\
Self-Judge & \ms{7.633}{0.183} & \ms{4.040}{0.152} & \ms{7.965}{0.224} & \ms{10.527}{0.268} & \ms{3.722}{0.158} & \ms{7.648}{0.181} & \ms{1.959}{0.145} & \ms{7.859}{0.279} \\
P(True) & \ms{2.561}{0.074} & \ms{3.072}{0.077} & \ms{3.234}{0.100} & \msb{1.921}{0.100} & \ms{2.008}{0.029} & \msb{1.478}{0.037} & \ms{3.958}{0.045} & \msb{2.529}{0.098} \\
\bottomrule
\end{tabular}

\vspace{8pt}
\textit{(b) PR-AUC of error retrieval} ($\uparrow$) \\[3pt]
\begin{tabular}{@{}lllllllll@{}}
\toprule
 & \multicolumn{4}{c}{OLMo-2-1B} & \multicolumn{4}{c}{OLMo-Hybrid-7B} \\
\cmidrule(lr){2-5}\cmidrule(lr){6-9}
Method & PAWS-X(s) & PAWS-X(f) & GSM(s) & TQA(s) & PAWS-X(s) & PAWS-X(f) & GSM(s) & TQA(s) \\
\midrule
Chance (incorr.) & 0.622 & 0.546 & 0.519 & 0.663 & 0.264 & 0.546 & 0.126 & 0.502 \\
\midrule
\multicolumn{9}{@{}l}{\textit{Model-intrinsic (\textbf{\textdagger} marks \textsc{TokenGauge} when it is best or tie-best)}} \\
\addlinespace[2pt]
\textsc{TokenGauge} & \msb{0.751}{0.013}\textsuperscript{\textbf{\textdagger}} & \ms{0.631}{0.017} & \ms{0.793}{0.017} & \msb{0.724}{0.022}\textsuperscript{\textbf{\textdagger}} & \ms{0.313}{0.017}\textsuperscript{\textbf{\textdagger}} & \ms{0.631}{0.017} & \msb{0.450}{0.041}\textsuperscript{\textbf{\textdagger}} & \ms{0.529}{0.024}\textsuperscript{\textbf{\textdagger}} \\
Sigmoid & \ms{0.712}{0.014} & \ms{0.601}{0.016} & \ms{0.726}{0.017} & \ms{0.688}{0.022} & \ms{0.293}{0.016} & \ms{0.531}{0.015} & \ms{0.287}{0.032} & \msb{0.539}{0.025} \\
Boosted & \ms{0.726}{0.014} & \msb{0.711}{0.015} & \msb{0.839}{0.015} & \msb{0.724}{0.019} & \ms{0.324}{0.017} & \ms{0.704}{0.015} & \ms{0.440}{0.040} & \ms{0.520}{0.022} \\
Softmax & \ms{0.729}{0.014} & \ms{0.697}{0.014} & \ms{0.721}{0.017} & \ms{0.651}{0.018} & \ms{0.272}{0.013} & \ms{0.690}{0.014} & \ms{0.247}{0.020} & \ms{0.493}{0.019} \\
\midrule
\multicolumn{9}{@{}l}{\textit{Common QE}} \\
\addlinespace[2pt]
MC Entropy & \ms{0.665}{0.015} & -- & \ms{0.616}{0.015} & \ms{0.662}{0.017} & \ms{0.270}{0.013} & -- & \ms{0.265}{0.021} & \ms{0.494}{0.018} \\
Self-Judge & \ms{0.666}{0.012} & \ms{0.708}{0.012} & \ms{0.539}{0.014} & \ms{0.650}{0.017} & \msb{0.354}{0.015} & \ms{0.545}{0.012} & \ms{0.157}{0.016} & \ms{0.513}{0.017} \\
P(True) & \ms{0.675}{0.015} & \ms{0.662}{0.016} & \ms{0.474}{0.019} & \ms{0.653}{0.022} & \ms{0.294}{0.017} & \msb{0.850}{0.010} & \ms{0.118}{0.013} & \ms{0.518}{0.025} \\
\bottomrule
\end{tabular}
\caption{Non-translation QE on paraphrasing on PAWS-X and question answering on GSM8k (GSM) and  TruthfulQA (TQA), in two complementary metrics: \textit{(a)} BCE loss ($\downarrow$) and \textit{(b)} PR-AUC of error retrieval ($\uparrow$, positive${=}$incorrect output). In \textit{(b)}, \emph{Chance (incorr.)} is the fraction of incorrect outputs, i.e.\ the chance-level PR-AUC. \emph{(s)} scores the model's self-generated output, judged by Gemini 2.5 Pro; \emph{(f)} force-decodes an existing paraphrase and uses the dataset gold label. `--' marks not-applicable cells: Monte Carlo entropy on every force-decoded column (there is no generation to resample). Bold marks the single best result in a column; \textbf{\textdagger} marks \textsc{TokenGauge} whenever it is the best model-intrinsic method or ties best.}
\label{tab:nonmt}
\end{table*}

\section{Training the Head on Substitute Data}
\label{sec:substitute-data}

\textsc{TokenGauge} is trained on the base model's own training data (Section~\ref{sec:method}), which keeps its scores close to the model's knowledge.
This data is not always available, however.
To test whether it is necessary, we add \textsc{TokenGauge} to a base model whose training data is \emph{not} public, the encoder-decoder NLLB-1.3B \citep{nllb}, and train the head on a substitute corpus, the general-purpose MT data TowerBlocks \citep{tower_llm_2024}, instead.
We then evaluate it on the same MT suite as the decoder-only bases (Table~\ref{tab:nllb}).
For NLLB, we drop segments exceeding its maximum input length, so external-metric scores differ slightly from Table~\ref{tab:general-full}.

\textbf{Substitute training data still gives a useful head, and the out-of-domain result carries over.}
On the decisive setting, out-of-domain BioMQM force-decoded against human judgments, \textsc{TokenGauge} (0.238 Pearson, 0.214 $\alpha$) beats the supervised CometKiwi (0.180, 0.169) and far exceeds Softmax and BoostedProb, similar to the Tower decoder-only base, now on an encoder-decoder model whose head never saw its own training data.
On in-domain WMT24 self-generated translations it is close to CometKiwi (0.671 vs.\ 0.692 Pearson).
So while the base model's own data is the natural choice, \textsc{TokenGauge} does not require it: a generic in-task corpus is enough to train a useful head, and the approach extends beyond decoder-only bases to an encoder-decoder one.

\begin{table*}[t]
\centering
\tiny
\setlength{\tabcolsep}{1pt}
\begin{tabular}{@{}lccccccccc@{}}
\toprule
Setting & \textsc{TokenGauge} & Sigmoid & Boosted & Softmax & CometKiwi & XCOMET-XXL-QE & LaBSE & BLASER-2.0-QE & MetricX-24-XXL \\
\midrule
\multicolumn{10}{l}{\textit{Pearson}} \\
WMT24 $\cdot$ self-gen & \ms{0.671}{0.006}\textsuperscript{\textbf{\textdagger}} & \ms{0.518}{0.008} & \ms{0.363}{0.006} & \ms{0.186}{0.007} & \ms{0.692}{0.006} & \ms{0.815}{0.005} & \ms{0.387}{0.009} & \ms{0.592}{0.007} & \msb{0.830}{0.003} \\
WMT24 $\cdot$ force-decode & \ms{0.156}{0.005}\textsuperscript{\textbf{\textdagger}} & \ms{0.159}{0.007} & \ms{0.098}{0.005} & \ms{0.063}{0.006} & \ms{0.337}{0.007} & \ms{0.373}{0.007} & \ms{0.120}{0.009} & \ms{0.206}{0.008} & \msb{0.377}{0.008} \\
BioMQM $\cdot$ self-gen & \ms{0.572}{0.013}\textsuperscript{\textbf{\textdagger}} & \ms{0.545}{0.021} & \ms{0.235}{0.009} & \ms{0.104}{0.009} & \ms{0.846}{0.009} & \msb{0.883}{0.008} & \ms{0.673}{0.018} & \ms{0.747}{0.013} & \ms{0.868}{0.008} \\
BioMQM $\cdot$ force-decode & \ms{0.238}{0.006}\textsuperscript{\textbf{\textdagger}} & \ms{0.125}{0.008} & \ms{0.116}{0.004} & \ms{0.051}{0.003} & \ms{0.180}{0.008} & \msb{0.320}{0.009} & \ms{-0.015}{0.006} & \ms{0.149}{0.008} & \ms{0.270}{0.009} \\
\midrule
\multicolumn{10}{l}{\textit{Spearman}} \\
WMT24 $\cdot$ self-gen & \ms{0.715}{0.006} & \ms{0.626}{0.007} & \ms{0.817}{0.004} & \ms{0.794}{0.004} & \ms{0.687}{0.006} & \ms{0.809}{0.005} & \ms{0.334}{0.010} & \ms{0.567}{0.007} & \msb{0.844}{0.004} \\
WMT24 $\cdot$ force-decode & \ms{0.230}{0.005} & \ms{0.203}{0.005} & \ms{0.255}{0.005} & \ms{0.262}{0.005} & \ms{0.266}{0.005} & \msb{0.359}{0.005} & \ms{0.018}{0.005} & \ms{0.131}{0.006} & \ms{0.347}{0.005} \\
BioMQM $\cdot$ self-gen & \ms{0.605}{0.014} & \ms{0.491}{0.017} & \ms{0.716}{0.011} & \ms{0.707}{0.011} & \ms{0.813}{0.008} & \msb{0.840}{0.007} & \ms{0.350}{0.020} & \ms{0.629}{0.014} & \ms{0.815}{0.008} \\
BioMQM $\cdot$ force-decode & \ms{0.275}{0.007} & \ms{0.200}{0.007} & \ms{0.306}{0.007} & \ms{0.335}{0.007} & \ms{0.274}{0.007} & \msb{0.355}{0.007} & \ms{-0.032}{0.007} & \ms{0.169}{0.007} & \ms{0.341}{0.007} \\
\midrule
\multicolumn{10}{l}{\textit{z-normalized Krippendorff $\alpha$}} \\
WMT24 $\cdot$ self-gen & \ms{0.608}{0.006}\textsuperscript{\textbf{\textdagger}} & \ms{0.491}{0.011} & \ms{0.282}{0.006} & \ms{0.154}{0.006} & \ms{0.630}{0.007} & \ms{0.754}{0.006} & \ms{0.348}{0.011} & \ms{0.537}{0.008} & \msb{0.762}{0.006} \\
WMT24 $\cdot$ force-decode & \ms{0.160}{0.005}\textsuperscript{\textbf{\textdagger}} & \ms{0.156}{0.006} & \ms{0.102}{0.005} & \ms{0.070}{0.006} & \ms{0.307}{0.007} & \msb{0.354}{0.006} & \ms{0.097}{0.009} & \ms{0.188}{0.007} & \ms{0.349}{0.007} \\
BioMQM $\cdot$ self-gen & \ms{0.551}{0.015}\textsuperscript{\textbf{\textdagger}} & \ms{0.508}{0.019} & \ms{0.196}{0.009} & \ms{0.100}{0.010} & \ms{0.800}{0.009} & \msb{0.830}{0.009} & \ms{0.601}{0.018} & \ms{0.690}{0.013} & \ms{0.808}{0.009} \\
BioMQM $\cdot$ force-decode & \ms{0.214}{0.007}\textsuperscript{\textbf{\textdagger}} & \ms{0.098}{0.008} & \ms{0.058}{0.005} & \ms{0.032}{0.003} & \ms{0.169}{0.008} & \msb{0.292}{0.009} & \ms{-0.029}{0.006} & \ms{0.128}{0.008} & \ms{0.249}{0.008} \\
\bottomrule
\end{tabular}
\caption{QE performance of \textsc{TokenGauge} against the baselines on the encoder-decoder NLLB-1.3B, with the head trained on the substitute corpus TowerBlocks. Bold marks the single best result in a row; \textbf{\textdagger} marks \textsc{TokenGauge} whenever it is the best model-intrinsic method or ties best.}
\label{tab:nllb}
\end{table*}

\end{document}